\documentclass[10pt,twocolumn]{article}
\usepackage{graphicx}
\usepackage{amsmath,amssymb,times,cite}
\usepackage{booktabs}
\usepackage{xcolor}
\usepackage{multirow}

\usepackage[hidelinks, bookmarks=false]{hyperref}
\hypersetup{
    colorlinks=true, 
    citecolor=blue,  
}

\usepackage{pifont}
\newcommand{\cmark}{\text{\ding{51}}}
\newcommand{\xmark}{\textcolor{lightgray}{\ding{55}}}

\newcommand{\bm}[1]{\mathbf{#1}} 

\newcommand\raiseT[2]{%
\setbox0\hbox{$#1{#2}$}\raise\dp0\box0}

\title{\Large\textbf{KAAN: Kolmogorov-Arnold Attention Network for Medical Image Segmentation}}
\author{Dalia Alzu'bi and A. Ben Hamza\\
Department of Cybersecurity and Intelligent Systems Engineering \\
Concordia University, Montreal, QC, Canada}
\date{}

\renewcommand{\paragraph}[1]{\vspace{.5em}\noindent\textbf{#1.}}
\renewcommand{\subparagraph}[1]{\vspace{.5em}\noindent\textit{#1.}}

\begin{document}
\maketitle

\begin{abstract}
Medical image segmentation remains a fundamental yet challenging task in computer-assisted diagnosis due to the inherent complexity of anatomical structures, variability in imaging modalities, and the presence of noise and artifacts. These challenges are further exacerbated by heterogeneous backgrounds and irregular object boundaries. To address these issues, we propose a novel U-shaped Kolmogorov-Arnold Attention Network (KAAN) architecture that synergistically integrates convolutional feature extraction with attention-guided Kolmogorov-Arnold network (AttenKAN) blocks. Each AttenKAN block is comprised of a global-local attention mechanism that balances local precision with global awareness, and a DualKAN module that captures anisotropic spatial relationships along width and height dimensions, improving segmentation of elongated or irregular structures, in conjunction with a KAN layer that provides a universal function approximation using Bernstein polynomial basis functions, enhancing nonlinear expressiveness. Extensive quantitative and qualitative evaluations across five publicly available datasets encompassing diverse modalities demonstrate that KAAN consistently achieves state-of-the-art performance, outperforming recent baselines, while maintaining computational efficiency.
\end{abstract}

\bigskip\noindent\textbf{Keywords}:\, Medical Image Segmentation; Kolmogorov-Arnold Networks; Bernstein Polynomials; Global-Local Attention.

\section{Introduction}
Medical image segmentation is a fundamental task in computer-assisted diagnosis, aiming to partition an image into semantically meaningful regions that correspond to anatomical structures or pathological areas~\cite{Houssein2024Review}. Its primary objective is to enable precise delineation of organs, tissues, and lesions, which is critical for a wide range of clinical applications, including disease diagnosis, treatment planning, surgical navigation, and longitudinal disease monitoring.

Despite its importance, medical image segmentation remains highly challenging due to the complex morphology of anatomical structures, variability across imaging modalities, and the presence of noise, artifacts, and low-contrast regions. These complexities demand models capable of capturing both fine-grained local details and global contextual dependencies, a requirement that traditional fully convolutional networks struggle to fulfill. Architectures such as U-Net~\cite{ronneberger2015u} and its variants, including U-Net++~\cite{zhou2018unet++} and Att-UNet~\cite{OktayAttentionU-Net}, have achieved notable success through hierarchical feature extraction and skip-connected encoder-decoder designs. However, the inherent locality of convolutional kernels limits their ability to model long-range spatial relationships, which are critical for distinguishing subtle boundaries and irregular structures in medical images.

Transformer-based models provide a strong alternative by leveraging self-attention mechanisms that capture global dependencies. Approaches such as MedT~\cite{Val2021medical}, TransUNet~\cite{chen2024transunet}, Swin-UNet~\cite{cao2022swin}, and UNETR~\cite{hatamizadeh2022unetr} have demonstrated compelling improvements in segmentation accuracy. Nevertheless, these architectures often incur substantial computational overhead, rely heavily on large-scale annotated datasets, and tend to compromise local precision, an essential requirement for segmenting small or highly irregular structures. To alleviate the computational burden of transformers, recent works have explored multilayer perceptron (MLP)-based designs, such as UNeXt~\cite{valanarasu2022unext}, Rolling-UNet~\cite{liu2024rolling}, and MS-UMLP~\cite{xie2024ms}, which employ token-mixing or channel-mixing strategies to enhance efficiency. While these models offer simplicity and speed, their representational capacity remains inherently constrained. MLPs rely on fixed activation functions and struggle to approximate highly nonlinear relationships without significantly increasing network depth or width, an approach that introduces optimization challenges, risks of overfitting, and unnecessary parameter growth. Furthermore, MLP layers lack mechanisms to encode spatial structure or directional dependencies, both of which are vital for capturing complex anatomical boundaries.

More recently, Kolmogorov-Arnold Networks (KANs)~\cite{Liu2024KAN} have emerged as a compelling alternative to MLPs by replacing fixed activation functions with learnable univariate function bases. Recent KAN-based segmentation models, such as U-KAN~\cite{li2025u} and ResU-KAN~\cite{wang2025resu}, have demonstrated that KAN layers offer superior nonlinear approximation capabilities, improved smoothness, and adaptive functional representation, enabling more expressive transformations compared to MLPs. However, existing KAN architectures primarily combine KAN layers within convolutional backbones and do not explicitly integrate them with structured attention mechanisms that capture global spatial context or directional dependencies.

Motivated by these limitations, we propose KAAN, a Kolmogorov-Arnold Attention Network that synergistically integrates convolutional feature extraction with attention-guided KAN modules. At the core of KAAN lies the AttenKAN block, which integrates a global-local attention mechanism with a novel DualKAN module comprising two parallel multi-head self-attention branches operating along the width and height dimensions. This bidirectional attention-KAN fusion strategy enables KAAN to jointly capture fine-grained local details, long-range global dependencies, and complex nonlinear feature interactions. The main contributions of this work are as follows:
\begin{itemize}
\item We propose KAAN, a unified U-shaped encoder-decoder architecture that incorporates convolutional and attention-guided KAN blocks. 
\item We introduce a DualKAN module that integrates parallel multi-head self-attention pathways along width and height dimensions, combined with Kolmogorov-Arnold layers parameterized by Bernstein polynomial basis functions. This design enables complementary global-local representation learning and enhances nonlinear expressiveness.
\item We conduct extensive evaluations on five publicly available datasets spanning ultrasound, dermoscopy, histopathology, MRI, CT, and endoscopy. Results demonstrate that KAAN achieves state-of-the-art segmentation performance, while maintaining computational efficiency.
\end{itemize}

\section{Related Work}
U-Net~\cite{ronneberger2015u} and its variants~\cite{zhou2018unet++,OktayAttentionU-Net,ruan2022malunet,yuan2023fm} established the foundations of medical image segmentation through encoder-decoder designs and skip connections. Despite their efficiency and strong localization ability, fully convolutional network-based models are intrinsically constrained by the locality of convolutional kernels and finite receptive fields, limiting their capacity to capture long-range contextual interactions that are crucial for distinguishing subtle boundaries and irregular anatomical morphologies. This limitation has motivated subsequent architecture families that explicitly model global context.

\paragraph{Transformer-based Methods} Transformers leverage self-attention for explicit modeling of long-range spatial dependencies. MedT~\cite{Val2021medical} demonstrated the potential of gated axial self-attention for medical segmentation, while TransUNet~\cite{chen2024transunet} combines a CNN encoder with a transformer bottleneck to balance local inductive biases and global context. EMCAD~\cite{Rahman2024EMCAD} introduces a lightweight multi-scale convolutional attention decoder that leverages depth-wise convolutions and gated attention. UKANETR~\cite{Chatterjee2026UKANETR} presents a Kansformer-based U-Net variant that replaces standard MLPs with KAN-based modules and incorporates channel attention. Recent frameworks include SET~\cite{wang2025set} based on superpixel embeddings. While Transformer-based approaches successfully model global interactions, they frequently entail high computational and memory costs, rely on large annotated datasets, and can struggle to preserve fine-grained spatial cues, an essential requirement for segmenting small or highly irregular structures. To address these challenges, recent works have begun exploring state-space models as alternatives. For instance, Swin-UMamba~\cite{Liu2024Swin-UMamba} proposes a pretrained Mamba-based U-Net that integrates multi-scale representations and global modeling capabilities.

\paragraph{MLP-based Methods} To alleviate the computational burden of Transformers, MLP-based models have re-emerged as efficient alternatives. UNeXt~\cite{valanarasu2022unext} introduces token-mixing MLPs for segmentation, Rolling-UNet~\cite{liu2024rolling} revitalizes MLP modeling for long-range dependencies within a U-Net-like pipeline, and MS-UMLP~\cite{xie2024ms} incorporates multi-scale mixer modules for spatial and channel mixing.  While MLP-based models offer simplicity and speed, their expressiveness is inherently bounded by fixed activation functions. MLPs struggle to approximate highly nonlinear relationships without substantially increasing depth or width, risking overfitting, and unnecessary parameter growth. Moreover, MLP layers do not naturally encode spatial structure or directional dependencies, both of which are vital for accurate delineation of complex anatomical boundaries.

\paragraph{KAN-based Methods} KANs have recently emerged as a powerful alternative to dense layers, replacing fixed activations with compositions of learnable univariate functions. In medical segmentation, U-KAN~\cite{li2025u} demonstrates that embedding KAN layers within a U-Net backbone improves nonlinear expressiveness and global approximation, while ResU-KAN~\cite{wang2025resu} extends this direction with residual convolutional attention and multi-scale pooling. PDS-UKAN~\cite{deng2025pds} enhances KAN segmentation via subdivision hopping connections. However, these architectures primarily situate KAN layers within convolutional backbones and do not explicitly integrate structured attention mechanisms that provide global spatial context or dual-branch directional reasoning. Our proposed KAAN model differs from existing approaches by (1) unifying learnable KAN activations with explicit global-local attention, (2) introducing dual-branch, width-height self-attention to capture anisotropic spatial context, and (3) adopting Bernstein-based KAN parameterization to enhance nonlinear expressiveness without incurring the high computational overhead characteristic of Transformer designs.

\section{Proposed Method}
In this section, we describe the semantic image segmentation task and provide a brief overview of Kolmogorov-Arnold networks. Then, we present the core components underpinning the architecture of the proposed model.

\paragraph{Problem Description} Let $\bm{I} \in \mathbb{R}^{H \times W \times 3}$ be an input image with height $H$ and width $W$.  The goal of semantic segmentation is to generate a pixel-wise segmentation mask $\bm{M} \in [C]^{H \times W}$, where $[C] = \{0, \dots, C-1\}$ denotes the discrete set of semantic class labels. Each pixel in $\bm{M}$ is assigned an integer corresponding to its respective semantic category.

\begin{figure}[!htb]
\centering
\includegraphics[width=3.2in]{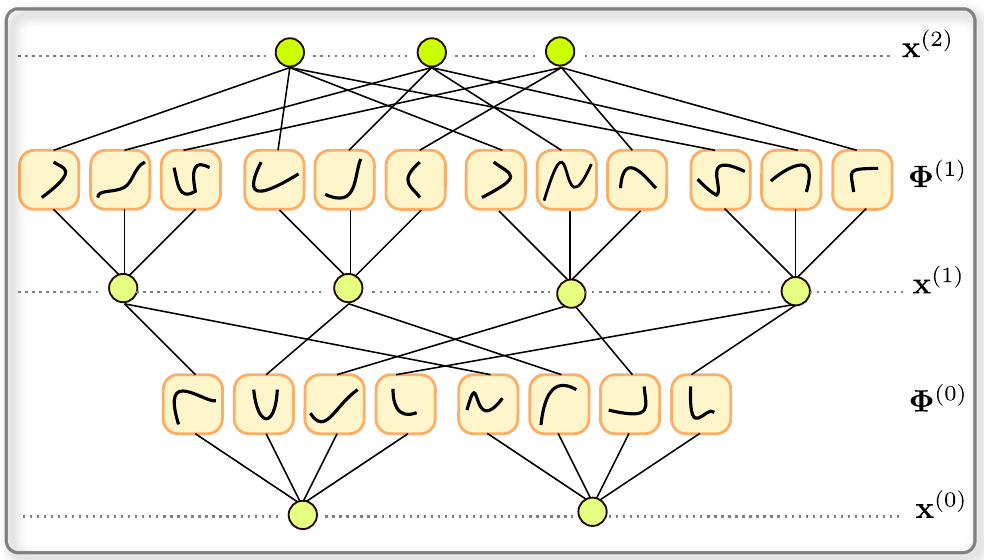}
\caption{Illustration of a two-layer KAN architecture.}
\label{Fig:KAN-architecture}
\end{figure}

\paragraph{Kolmogorov-Arnold Networks} KANs are grounded in the Kolmogorov-Arnold representation theorem~\cite{Braun2009KANTH,Johannes2021KANTH}, which essentially states that any continuous multivariate function defined over a bounded domain can be represented as a finite composition of continuous univariate functions. The KAN layer~\cite{Liu2024KAN} serves as the core computational unit, parameterized by a matrix $\mathbf{\Phi}=(\phi_{q,p})$ of one-dimensional functions. Each trainable activation function $\phi$ is formulated as a weighted combination of a Sigmoid Linear Unit (SiLU) and a spline function:
\begin{equation}
\phi(x) = w_{b}\text{SiLU}(x) + w_{s}\text{spline}(x),
\label{Eq:spline}
\end{equation}
where $w_{b}$ and $w_{s}$ are learnable parameters optimized during training, and $\text{spline}(x) = \sum_{i}c_{i}B_{i}(x)$ denotes a weighted sum of B-spline basis functions with learnable coefficients $c_{i}$. For an input feature $\mathbf{x}^{(\ell)}\in\mathbb{R}^{F_{\ell}}$, the $\ell$-th KAN layer produces an output $\mathbf{x}^{(\ell+1)} \in \mathbb{R}^{F_{\ell+1}}$ as:
\begin{equation}
\begin{split}
	\bm{x}^{(\ell+1)} &= \text{KAN}^{(\ell)}(\bm{x}^{(\ell)}) \\
	& =\underbrace{\begin{pmatrix}
			\phi_{1,1}^{(\ell)}(\cdot) & \dots  & \phi_{1,F_{\ell}}^{(\ell)}(\cdot)\\
			\vdots & \ddots & \vdots\\
			\phi_{F_{\ell+1},1}^{(\ell)}(\cdot) & \dots  & \phi_{F_{\ell+1},F_{\ell}}^{(\ell)}(\cdot)
	\end{pmatrix}}_{\bm{\Phi}^{(\ell)}} \bm{x}^{(\ell)}
\end{split}
\end{equation}
where $\bm{\Phi}^{(\ell)}=(\phi_{q,p}^{(\ell)})$ is an $F_{\ell+1}\times F_{\ell}$ matrix of functions associated with $\text{KAN}^{(\ell)}$. Similar to MLPs, multiple KAN layers can be stacked to form a deep KAN, enabling the model to learn hierarchical representations and capture complex patterns more effectively. A deep KAN consists of $L$ layers, where each layer applies a transformation to the input using a matrix of learnable functions, as illustrated in Figure~\ref{Fig:KAN-architecture}.

\begin{figure*}[!htb]
\centering
\includegraphics[scale=0.67]{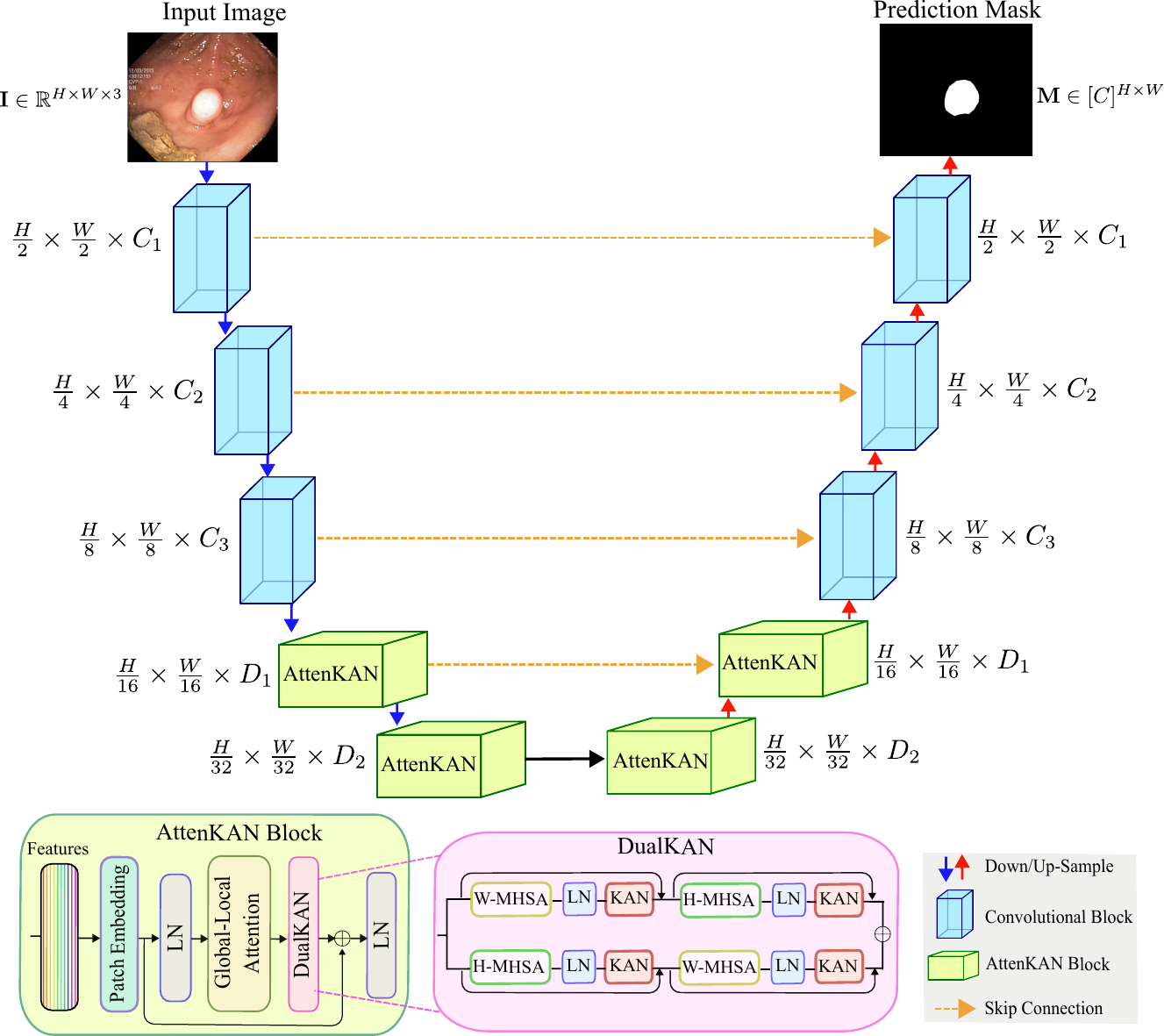}
\caption{Network architecture of the proposed KAAN model. The model adopts a U-shaped encoder-decoder framework, incorporating skip connections to bridge corresponding encoder and decoder layers to facilitate multi-scale feature integration. The initial convolutional stage comprises 2D convolution blocks with batch normalization and ReLU activation, while the subsequent attention KAN stage integrates a global-local attention mechanism and a DualKAN module comprised of alternating multi-head self-attentions along the width and height dimensions of the feature map and a KAN layer for expressive feature representation.}
\label{Fig:ModelArchitecture}
\end{figure*}

\paragraph{Architecture Overview} The overall architecture of the proposed KAAN model follows a symmetric U-shaped encoder-decoder design, integrating convolutional feature extraction with attention-guided KAN modules to capture both local details and global contextual information, as illustrated in Figure~\ref{Fig:ModelArchitecture}. The encoder begins with a series of convolutional blocks that progressively downsample the input image $\bm{I} \in \mathbb{R}^{H \times W \times 3}$ while extracting hierarchical features, followed by AttenKAN blocks that incorporate patch embedding, global-local attention, and DualKAN modules to enhance nonlinear expressiveness and model directional dependencies along width and height dimensions through alternating multi-head self-attention and KAN layers. The output feature map of the $\ell$-th convolutional block is of size $H /{2^\ell}\times W/{2^\ell}\ \times C_{\ell}$ for $\ell\in\{1,\dots,L\}$, while the output of the $k$-th AttenKAN block is of size $H /{2^{L+k}}\times W/{2^{L+k}}\ \times D_{k}$ for $k\in\{1,\dots,K\}$, where $L$ and $K$ denote the numbers of convolutional blocks and AttenKAN blocks, respectively. At the bottleneck, these components enhance nonlinear expressiveness and directional dependencies through alternating width- and height-based multi-head self-attention combined with KAN layers. The decoder mirrors the encoder in reverse, employing hierarchical upsampling and skip connections to restore spatial resolution and recover fine-grained details. Finally, a $1\times 1$ convolution maps the refined features to a pixel-wise segmentation mask of the same spatial dimensions as the input image.

\subsection{Encoder}
The encoder of the KAAN model is composed of two main stages: an initial convolutional stage followed by an attention-based Kolmogorov-Arnold network (AttenKAN) stage.

\paragraph{Convolutional Stage} This stage consists of $L$ convolutional blocks designed to extract local features. Each block includes a $3\times3$ convolutional layer, followed by batch normalization (BN) and a ReLU activation function:
\begin{equation}
\bm{X}^{(\ell)} = \text{ReLU}(\text{BN}(\text{Conv}(\bm{X}^{(\ell-1)}))),\quad \ell=1,\dots, L.
\end{equation}
Here, $\bm{X}^{(\ell)}$ is the output of the $\ell$-th convolutional block, with $\bm{X}^{(0)}$ representing the input image $\bm{I}$. Downsampling is achieved through a $2\times2$ max-pooling layer applied after each block. The resulting feature map $\bm{X}^{(L)}$ is subsequently refined through the Attention KAN stage for global-local dependency modeling.

\paragraph{AttenKAN Stage} This stage comprises $K$ subsequent blocks, each integrating a patch embedding layer, layer normalization, a global-local attention mechanism, and a dual KAN module. The dual KAN module is composed of two parallel branches, each equipped with multi-head self-attention (MHSA) mechanisms applied along the height and width dimensions of the feature map, coupled with KAN layers utilizing Bernstein polynomials as basis functions. Residual connections are also incorporated to retain and reuse low-level features from earlier layers.

\subparagraph{Patch Embedding} The output from the $L$-th convolutional block is the feature map $\mathbf{X}^{(L)} \in \mathbb{R}^{\frac{H}{2^L} \times \frac{W}{2^L} \times C_L}$, which serves as input to the first AttenKAN block. It is converted into a tokenized feature matrix $\mathbf{Y} \in \mathbb{R}^{N\times D}$ using a patch embedding layer, where $N$ is the total number of patches and $D$ is the embedding dimension. This layer follows the Vision Transformer~\cite{dosovitskiy2020image} framework, where the input feature map is partitioned into non-overlapping flattened patches and then projected into a latent embedding space using a learnable linear projection. To enhance training stability, layer normalization (LN) is performed on the tokenized feature matrix $\bm{Y}$, and the resulting normalized representation $\text{LN}(\bm{Y})$ is subsequently used as input to the global-local attention mechanism.

\subparagraph{Global-Local Attention} This mechanism aims to jointly capture fine-grained local details and broad global context within feature maps~\cite{Shaon2024GL}, ensuring that the network does not lose local precision while gaining global awareness, which is critical for tasks such as medical image segmentation. Local features are extracted using multi-scale convolutions with small kernels and aggregated into a local attention map, while global context is captured via large-kernel convolution to form a global attention map. The output $\bm{Y}_{\text{local}}$ of the local attention is obtained by computing attention within local regions using multiple small kernel sizes $k \in \{3, 5, 7\}$, weighting the values based on learned importance, and then combining these enhanced features with the original input through residual connections, resulting in a refined map that captures local structures at different scales. Instead of attending to all positions globally, local attention limits its scope to nearby regions, making it effective for capturing textures, edges, and small objects. In contrast, the global attention output $\bm{Y}_{\text{global}}$ is computed by applying attention over the full spatial extent using large kernels, weighting values based on global similarity scores, and combining them with the original input through residual connections, resulting in a context-aware representation that complements local details. Both attention outputs are fused through learnable coefficients, allowing the network to dynamically balance local precision and global awareness. Specifically, the output of the global-local (GL) attention mechanism is given by
\begin{equation}
\text{GL}(\text{LN}(\bm{Y})) = \alpha_{\text{local}} \bm{Y}_{\text{local}} + \alpha_{\text{global}} \bm{Y}_{\text{global}},
\end{equation}
where $\alpha_{\text{local}}$ and $\alpha_{\text{global}}$ are learnable weight parameters.

\subparagraph{DualKAN Module} This module is a core component within the KAAN model architecture, designed to process the global-local feature matrix through two parallel branches, a top branch and a bottom branch, which respectively enhance spatial dependencies along the width and height dimensions of the feature map. Each branch alternates between width and height multi-head self-attention mechanisms (W-MHSA and H-MHSA) and KAN layers to capture directional relationships and nonlinear feature interactions. We approximate each trainable activation function of the KAN layer over the interval $[0,1]$ using a weighted combination of a SiLU function and a Bernstein polynomial function:
\begin{equation}
\tilde{\phi}(z)=\tilde{w}_{b}\text{SiLU}(z) + \tilde{w}_{s}\text{Bern}(z),
\label{Eq:Bernstein}
\end{equation}
where
\begin{equation}
\text{Bern}(z) = \sum_{r=0}^{R} \theta_{r} P_{r,R}(z) = \sum_{r=0}^{R} \theta_{r} {R\choose r}z^{r}(1-z)^{R-r}
\end{equation}
is a weighted sum of Bernstein basis polynomials $P_{r,R}$ of degree $R$, and $\theta_{r}$ are the learnable Bernstein coefficients. Bernstein-based KAN offers global, smooth function approximation, while being memory efficient due to the recurrence avoiding explicit storage of all polynomial terms. The choice of Bernstein polynomials is motivated by their global support over the interval $[0,1]$, meaning that each basis function influences the entire input domain. This global support results in smooth and stable approximations, where any change to a single coefficient affects the output across the full range.

Given the global-local feature map $\bm{Y}_{\text{GL}}=\text{GL}(\text{LN}(\bm{Y}))$, the output of the top branch of DualKAN is given by
\begin{equation}
\bm{Y}_{\text{top}} = \text{DualKAN}(\bm{Y}_{\text{GL}}) = \bm{Y}_{W}^{\text{top}} + \bm{Y}_{H}^{\text{top}},
\end{equation}
where
\begin{equation}
\bm{Y}_{W}^{\text{top}} = \text{KAN}(\text{LN}(\text{W-MHSA}(\bm{Y}_{\text{GL}})))+ \bm{Y}_{\text{GL}},
\end{equation}
and
\begin{equation}
\bm{Y}_{H}^{\text{top}}= \text{KAN}(\text{LN}(\text{H-MHSA}(\bm{Y}_{W}^{\text{top}})))+ \bm{Y}_{W}^{\text{top}}.
\end{equation}
The width-multi-head self-attention (W-MHSA) captures long-range dependencies across the width dimension of the feature map. This means it focuses on how features relate horizontally across the feature map, enabling the model to learn contextual relationships between spatial positions along the width and hence capturing horizontal dependencies, such as relationships between pixels or patches across columns, which is crucial for recognizing elongated structures or patterns that span horizontally. On the other hand, the height-multi-head self-attention (H-MHSA) enables the model to learn vertical dependencies across rows, and is particularly useful for capturing features that extend vertically, such as tall objects or hierarchical spatial patterns. This design of combining W-MHSA and H-MHSA in dual branches ensures that the network models directional dependencies efficiently, while effectively capturing anisotropic spatial relationships. Similarly, the output of the bottom branch is given by
\begin{equation}
\bm{Y}_{\text{bottom}} = \bm{Y}_{H}^{\text{bottom}} + \bm{Y}_{W}^{\text{bottom}},
\end{equation}
where
\begin{equation}
\bm{Y}_{H}^{\text{bottom}} = \text{KAN}(\text{LN}(\text{H-MHSA}(\bm{Y}_{\text{GL}})))+ \bm{Y}_{\text{GL}},
\end{equation}
and
\begin{equation}
\bm{Y}_{W}^{\text{bottom}}= \text{KAN}(\text{LN}(\text{W-MHSA}(\bm{Y}_{H}^{\text{bottom}})))+ \bm{Y}_{H}^{\text{bottom}}.
\end{equation}
Each branch captures contextual dependencies along both width and height dimensions, and their outputs are combined through element-wise addition to integrate complementary representations from the upper and lower branches. This fusion enables the model to jointly encode bidirectional spatial relationships, effectively unifying width-oriented and height-oriented contextual reasoning into a unified representation. Hence, the output of the AttenKAN block can be expressed as:
\begin{equation}
\text{AttenKAN}(\bm{Y}) = \text{LN}\big(\text{DualKAN}(\text{GL}(\text{LN}(\bm{Y})))\big) + \bm{Y},
\end{equation}
The design of AttenKAN leverages global-local attention together with the DualKAN module to achieve efficient feature fusion. The global-local attention mechanism models local details and global context, whereas DualKAN enriches nonlinear expressiveness via KAN layers and dual multi-head attention branches along the height and width dimensions of the feature map. The fused features are then passed through the bottleneck, and subsequently fed into the decoder.

\subsection{Decoder}
The decoder in KAAN is designed to generate a segmentation mask from the compact, context-rich representations produced by the encoder and bottleneck, following a hierarchical structure that mirrors the encoder in reverse to progressively restore spatial resolution while preserving semantic depth. The decoder begins by upsampling the low-resolution feature maps using bilinear interpolation to double the spatial dimensions at each stage, and combines these with learnable convolutional layers to refine interpolated features and minimize artifacts. To recover fine-grained details lost during downsampling, the decoder employs skip connections that concatenate encoder feature maps with the corresponding upsampled decoder outputs, injecting high-frequency spatial information and structural cues into deeper representations for accurate boundary delineation. This fusion of shallow and deep features is critical for medical segmentation tasks where precise anatomical boundaries matter. After concatenation, the fused features pass through convolutional blocks, which integrate multi-scale information, suppress upsampling artifacts, and enhance the representation before moving to the next decoding level. By progressively refining features at each stage, the decoder ensures that both global context and local details are preserved. Finally, the decoder outputs a full-resolution feature map that is passed through a prediction layer, typically a $1\times 1$ convolution, to map the refined features to the desired number of classes and produces a pixel-wise segmentation mask. By leveraging hierarchical upsampling, skip connections, and progressive refinement, the decoder ensures that KAAN effectively combines global context with local detail, enabling precise segmentation of complex anatomical structures.

\section{Experiments}
In this section, we evaluate our proposed method against state-of-the-art  medical image segmentation approaches. To ensure reproducibility, we first detail our experimental setup, datasets, evaluation metrics, and implementation details. Then, we provide quantitative and qualitative results, alongside ablation studies that analyze the contribution of each individual component.

\subsection{Experimental Setup}
\paragraph{Datasets} We demonstrate and analyze the performance of the proposed image segmentation model on six datasets: Breast UltraSound Images (BUSI)~\cite{al2020dataset}, Gland Segmentation in Colon Histology Images Challenge Contest (GlaS)~\cite{gland}, CVC-ClinicDB~\cite{cvc}, International Skin Imaging Collaboration (ISIC-2018)~\cite{codella2018skin}, Automated Cardiac Diagnosis Challenge (ACDC)~\cite{bernard2018deep}, and the Synapse multi-organ segmentation dataset (Synapse). These datasets span diverse imaging modalities and provide a comprehensive basis for evaluating the proposed model.

\begin{itemize}
\item \textbf{BUSI} consists of ultrasound images depicting normal, benign, and malignant breast cancer instances, each paired with a segmentation mask corresponding to the affected area \cite{al2020dataset}. We used 647 images, focusing exclusively on benign and malignant cases while omitting normal instances to emphasize tumor segmentation tasks \cite{li2025u}, to distinguish between the breast lesions, thus offering valuable perspectives for breast cancer diagnostics.

\item \textbf{GlaS} includes 612 Standard Definition (SD) frames extracted from 31 video sequences, obtained from 23 patients, with each frame exhibiting a resolution of $384\times 288$. We employed 165 images from this collection \cite{li2025u}, rescaled to a resolution of $512\times 512$.

\item \textbf{CVC-ClinicDB} is a publicly available repository for polyp identification. It contains 612 images, each with a resolution of $384\times 288$, derived from 31 colonoscopy sequences. All images were resized to $256\times 256$.

\item \textbf{ISIC} comprises 2594 high-resolution images captured by cameras, each accompanied by segmentation masks delineating lesion edges and boundaries. This collection encompasses a broad range of skin lesion categories, including benign and malignant lesions, providing a benchmark for evaluating segmentation methods.

\item \textbf{ACDC} encompasses MRI scans obtained from patients utilizing diverse MRI scanners, depicting cardiac anatomy across short-axis slices spanning from the base to the apex of the left ventricle \cite{bernard2018deep}. Each MRI examination was performed under breath-hold conditions, featuring slice thicknesses varying from 5 to 8 mm and the spatial in-plane resolution ranging from 0.83 to 1.75 mm$^2$/pixel. Ground truth labels delineate the left ventricle (LV), right ventricle (RV), and myocardium (MYO) for every patient scan. Each slice is resized to $256 \times 256$.

\item \textbf{Synapse} is a widely used benchmark for training and evaluating models on abdominal organ segmentation from CT scans. It comprises 30 patient cases containing a total of 3,779 axial abdominal CT slices, each with a cross-sectional resolution of 512 × 512. The dataset consists of eight abdominal organs (classes): aorta, gallbladder, left kidney, right kidney, liver, pancreas, spleen, and stomach. These organs present varying shapes, sizes, contrasts, and anatomical variability, making the dataset challenging.
\end{itemize}

\paragraph{Evaluation Metrics} To assess segmentation performance and compare our approach against competitive baselines, we employ three evaluation metrics: the overlap-based Intersection over Union (IoU) and Dice Similarity Coefficient (DSC), as well as the boundary-sensitive Hausdorff Distance (HD95). For a predicted mask $P$ and ground-truth mask $G$, IoU is defined as:
\begin{equation}
    \text{IoU} = \frac{|P \cap G|}{|P \cup G|},
\end{equation}
which measures the degree of overlap between the predicted and ground-truth masks. Similarly, DSC is given by:
\begin{equation}
    \text{DSC} = \frac{2 \times |P \cap G|}{|P| + |G|},
\end{equation}
quantifying the similarity between $P$ and $G$, while HD95 measures boundary precision by computing the maximum deviation between the two masks, focusing on the 95th percentile of the nearest point distances to eliminate the impact of small, outlying segmentation artifacts:
\begin{equation}
	\text{HD95}(P,G) = \max\{d_{95}(P,G), d_{95}(G,P)\}.
\end{equation}
Higher IoU and DSC scores (\%) indicate better segmentation performance, whereas lower HD95 values, reported in millimeters (mm), reflect improved boundary accuracy.

\paragraph{Baseline Methods} We evaluate the performance of our KAAN model against various state-of-the-art methods, including Att-UNet~\cite{OktayAttentionU-Net}, MedT~\cite{Val2021medical}, UNeXt~\cite{valanarasu2022unext}, Rolling-Unet~\cite{liu2024rolling}, U-Mamba~\cite{ma2024u}, U-KAN~\cite{li2025u}, PDS-UKAN \cite{deng2025pds}, TPFIANet \cite{zhao2025tpfianet}, ResU-KAN \cite{wang2025resu}, RWKV-UNet~\cite{jiang2025rwkv}, UWT-Net \cite{zhang2025uwt}, SET~\cite{wang2025set}, U-NET V2~\cite{PengU-NetV2}, and AttTransCFusion \cite{zhou2025attention}.

\paragraph{Implementation Details} All experiments were conducted on a Linux workstation equipped with a single NVIDIA RTX A4500 GPU (20 GB memory) using the PyTorch framework. For binary segmentation tasks (BUSI, ISIC, CVC-ClinicDB, GlaS), we used a batch size of 8, while for the multi-class ACDC and Synapse datasets, a batch size of 16 was employed. The feature dimensions were set to $C_1 = 32$, $C_2 = 64$, $C_3 = 256$, $D_1 = 320$, and $D_2 = 512$, with the Bernstein polynomial degree set to $R=3$. Model optimization was performed using the Adam optimizer with an initial learning rate of $10^{-4}$, scheduled via cosine annealing to decay to a minimum of $10^{-5}$. Each dataset was split into 80\% training and 20\% testing sets. For binary segmentation tasks, the loss function is a weighted sum of binary cross-entropy and Dice loss, whereas for the multi-class ACDC and Synapse datasets, we used a weighted sum of cross-entropy and Dice loss. The model was trained for 400 epochs, and performance metrics are reported as the mean and standard deviation over five runs with different random seeds.

\begin{table*}[!htb]
	\caption{Performance comparison of our method against strong baselines on the BUSI, GlaS, and CVC datasets. The best results are in bold and the second best are underlined. Entries marked with ``--'' indicate unavailable baseline code.}
	\smallskip
	\setlength\tabcolsep{3.8pt}
	\centering
	\scriptsize
	
	\begin{tabular}{lcccccccccccc}
		\toprule
		& & & \multicolumn{3}{c}{BUSI} & \multicolumn{3}{c}{GlaS} & \multicolumn{3}{c}{CVC-ClinicDB} \\
		\cmidrule(lr){4-6} \cmidrule(lr){7-9} \cmidrule(lr){10-12}
		Method & Params(M) $\downarrow$ & FLOPS(G)$\downarrow$ & IoU$\uparrow$ & DSC$\uparrow$ & HD95 $\downarrow$ & IoU$\uparrow$ & DSC$\uparrow$ & HD95 $\downarrow$ & IoU$\uparrow$ & DSC$\uparrow$ & HD95 $\downarrow$ \\
		\midrule
		Att-UNet~\cite{OktayAttentionU-Net} & 34.9 & 533.1 & 55.18$\pm$3.61 & 70.22$\pm$2.88 & 8.36$\pm$2.11 & 86.84$\pm$1.19 & 92.89$\pm$0.65 & \underline{0.82$\pm$0.29} & 84.52$\pm$0.51 & 91.46$\pm$0.25 & 20.54$\pm$1.85 \\
		MedT~\cite{Val2021medical} & 98.3 & 131.5 & 52.15$\pm$3.47 & 67.68$\pm$3.18 & 10.23$\pm$1.17 & 75.47$\pm$3.46 & 85.92$\pm$2.93 & 1.04$\pm$0.12 & 60.08$\pm$0.92 & 79.18$\pm$1.05 & 12.44$\pm$1.35 \\
		UNeXt~\cite{valanarasu2022unext} & \textbf{1.47} & \underline{4.58} & 61.78$\pm$1.46 & 75.52$\pm$0.91 & 8.33$\pm$0.42 & 83.95$\pm$1.09 & 91.22$\pm$0.67 & 1.04$\pm$0.10 & 74.83$\pm$0.24 & 85.36$\pm$0.17 & 11.10$\pm$0.98 \\
		Rolling-Unet~\cite{liu2024rolling} & \underline{1.78} & 16.82 & 61.00$\pm$0.64 & 74.67$\pm$1.24 & \underline{6.19$\pm$0.62} & 86.42$\pm$0.96 & 92.63$\pm$0.62 & 1.00$\pm$0.08 & 82.87$\pm$1.47 & 90.48$\pm$0.83 & 9.76$\pm$0.85 \\
		U-Mamba~\cite{ma2024u} & 86.3 & 2087 & 61.81$\pm$3.24 & 75.55$\pm$3.01 & 8.01$\pm$0.39 & 87.01$\pm$0.39 & 93.02$\pm$0.24 & 0.99$\pm$0.11 & 84.79$\pm$0.58 & 91.88$\pm$0.29 & 8.26$\pm$0.72 \\
		U-KAN~\cite{li2025u} & 6.35 & 14.02 & 63.38$\pm$2.83 & 76.42$\pm$2.90 & 7.19$\pm$0.18 & 87.64$\pm$0.32 & 93.37$\pm$0.16 & 0.98$\pm$0.22 & 85.05$\pm$0.53 & 91.88$\pm$0.29 & 7.14$\pm$0.61 \\
		PDS-UKAN \cite{deng2025pds} & -- & -- & 62.74$\pm$ - & 76.99$\pm$ - & -- & \underline{88.55$\pm$ -} & \underline{93.93$\pm$ -} & -- & -- & -- & -- \\
		TPFIANet \cite{zhao2025tpfianet} & -- & -- & 66.20$\pm$0.28 & 75.84$\pm$0.26 & -- & -- & -- & -- & 84.88$\pm$0.37 & 91.32$\pm$0.25 & -- \\
		ResU-KAN \cite{wang2025resu} & 10.33 & 72.37 & \underline{67.74$\pm$1.35} & \underline{79.92$\pm$0.73} & 10.74$\pm$0.76 & 87.99$\pm$0.44 & 93.61$\pm$0.24 & 1.01$\pm$0.06 & 85.38$\pm$0.87 & 92.12$\pm$0.56 & \underline{2.14$\pm$0.25} \\
		RWKV-UNet~\cite{jiang2025rwkv} & 17.4 & 14.64 & 60.51$\pm$1.46 & 75.49$\pm$0.45 & 7.39$\pm$0.26 & 84.51$\pm$3.97 & 91.04$\pm$2.12 & 1.76$\pm$0.19 & 75.79$\pm$0.85 & 82.96$\pm$0.55 & 14.57$\pm$1.25 \\
		UWT-Net \cite{zhang2025uwt} & 29.54 & 32.44 & 66.57$\pm$0.56 & 79.65$\pm$0.56 & 6.67$\pm$0.55 & 88.26$\pm$0.26 & 93.76$\pm$0.16 & 1.14$\pm$0.12 & \textbf{86.08$\pm$2.46} & \underline{92.46$\pm$1.50} & 5.88$\pm$0.52 \\
		\midrule
		\textbf{KAAN (ours)} & 6.93 & \textbf{2.92} & \textbf{68.65$\pm$0.36} & \textbf{80.25$\pm$0.40} & \textbf{4.85$\pm$0.48} & \textbf{89.01$\pm$0.10} & \textbf{94.16$\pm$0.55} & \textbf{0.81$\pm$0.10} & \underline{85.85$\pm$0.20} & \textbf{92.64$\pm$0.50} & \textbf{1.17$\pm$0.15} \\
		\bottomrule
	\end{tabular}
	\label{tab1}
\end{table*}

\subsection{Results and Analysis}
\paragraph{Quantitative Results} Table~\ref{tab1} presents a comprehensive comparison of KAAN against state-of-the-art segmentation models across the BUSI, GlaS, and CVC-ClinicDB datasets using IoU, DSC, and the boundary-aware HD95 metric. KAAN consistently delivers superior or competitive performance while maintaining computational efficiency. On the BUSI dataset, KAAN achieves the highest scores, outperforming its closest competitor, ResU-KAN, by margins of 0.91\% in IoU and 0.33\% in DSC, demonstrating its ability to capture fine-grained details in breast ultrasound images, while also yielding the lowest HD95 value, indicating KAAN's improved boundary delineation compared to all competing methods. For the GlaS dataset, which involves gland segmentation in histology images, KAAN surpasses PDS-UKAN, the second-best method, by 0.46\% in IoU and 0.23\% in DSC, highlighting its robustness in handling complex tissue structures, while also obtaining the lowest HD95 value, reflecting precise segmentation of complex glandular structures. Although UWT-Net attains the top IoU on CVC-ClinicDB with a slight advantage of 0.23\%, KAAN leads in DSC by 0.18\%, indicating better overall segmentation consistency for colonoscopy images, and also achieves the lowest HD95. Beyond accuracy, KAAN exhibits a well-balanced trade-off between performance and efficiency, achieving the lowest FLOPs (2.92G) and a modest parameter count (6.93M), significantly outperforming heavier models such as MedT and U-Mamba.

All reported results in Table~\ref{tab1} correspond to the mean and standard deviation computed over five independent runs with different random seeds, ensuring robustness against training variability. To further validate the observed improvements, we conducted paired two-sided Wilcoxon signed-rank tests comparing KAAN with the top-performing baselines on each dataset. The results confirm that the performance gains on BUSI and GlaS are statistically significant ($p < 0.05$). For the CVC-ClinicDB dataset, where performance margins are comparatively smaller, the improvements may not always reach conventional significance thresholds; however, KAAN consistently achieves simultaneous gains across both overlap-based (DSC) and boundary-based (HD95) metrics, whereas competing methods often exhibit larger discrepancies between these measures. We have also performed five-fold cross-validation results on the BUSI and GlaS datasets. The cross-validation results are consistent with our original 80/20 split results, with comparable mean performance reported in Table~\ref{tab1}, thereby validating the reliability of our original evaluation. On the other hand, while various methods, which report higher scores on CVC-ClinicDB, use different train/test splits, data augmentation strategies, or incorporate additional polyp datasets (e.g., Kvasir) during training, our evaluation strictly uses an 80/20 split of CVC-ClinicDB alone, without external data, to ensure a fair and controlled comparison among all reported baselines in the table.

\smallskip\noindent Table~\ref{Table:ISIC} reports the performance of KAAN on the ISIC 2018 dermoscopic image segmentation benchmark compared to a wide range of state-of-the-art baselines, including transformer-based models, hybrid architectures, and U-Net variants. KAAN achieves the highest scores attaining an IoU of 84.72\% and a DSC of 91.60\%, thereby surpassing SET by 0.08\% in IoU and U-Net V2 by 0.08\% in DSC, while also achieving the lowest HD95 value, indicating superior boundary precision. Although these margins may appear small, KAAN demonstrates consistent performance across both metrics, whereas competing models such as SET and U-Net V2 exhibit larger discrepancies, up to 0.62\% in DSC and 0.57\% in IoU, indicating less balanced performance. This stability highlights KAAN's ability to maintain robust segmentation quality even under challenging dermoscopic conditions characterized by irregular lesion boundaries, varying illumination, and complex texture patterns. Overall, KAAN demonstrates consistent performance across both overlap-based (IoU, DSC) and boundary-based (HD95) metrics.
\begin{table}[!htb]
\caption{Performance comparison of our model and baselines on the ISIC dataset.}
\smallskip
\setlength{\tabcolsep}{18pt}
\centering
\small
\begin{tabular}{@{}lccc@{}}
	\toprule[1pt]
	Method & IoU & DSC & HD95 \\ \midrule[.8pt]
	Att-UNet \cite{OktayAttentionU-Net} & 78.43 & 87.91 & \underline{1.66$\pm$0.14} \\
	MedT \cite{Val2021medical} & 79.54 & 87.35 & 1.89$\pm$0.31 \\
	TransUNet \cite{chen2024transunet} & 80.51 & 88.91 & 4.53$\pm$0.59 \\
	UNeXt \cite{valanarasu2022unext} & 81.70 & 89.70 & 1.66$\pm$0.18 \\
	Rolling-UNet \cite{liu2024rolling} & 83.74 & 90.90 & 1.99$\pm$0.07 \\
	UCTransNet \cite{wang2022uctransnet} & 81.98 & 89.66 & 1.66$\pm$0.29 \\
	SET~\cite{wang2025set} & \underline{84.64} & 90.98 & 2.49$\pm$0.26 \\
	U-NET V2~\cite{PengU-NetV2} & 84.15 & \underline{91.52} & 1.93$\pm$0.21 \\
	CTO ~\cite{Lin2025CTO} & 84.00 & 90.60 & 3.78$\pm$0.15 \\
	\midrule[.8pt]
	\textbf{KAAN} & \textbf{84.72} & \textbf{91.60} & \textbf{1.43$\pm$0.12} \\ 
	\bottomrule[1pt]
\end{tabular}
\label{Table:ISIC}
\end{table}

\smallskip\noindent Table~\ref{Table:ACDC} provides a detailed comparison of KAAN against a diverse set of state-of-the-art segmentation models on the ACDC dataset, evaluated across three cardiac structures: Right Ventricle (RV), Myocardium (Myo), and Left Ventricle (LV). For nnFormer, which is typically designed as a 3D architecture, we report results obtained using its 2D configuration under the same slice-wise evaluation protocol, consistent with prior works adopting this setting. KAAN achieves the highest DSC scores for both RV and LV, outperforming AttTransCFusion by 2.15\% on RV and surpassing ACM-UNet by 0.52\% on LV. These improvements are particularly noteworthy because RV and LV are among the most structurally variable chambers, where accurate segmentation is critical for reliable cardiac function assessment. Although TABNet attains the best DSC for the Myocardium, exceeding KAAN by 0.88\%, our model demonstrates superior overall consistency across all three structures. This balanced performance is reflected in the average DSC score, where KAAN achieves 93.30\%, outperforming AttTransCFusion, the strongest baseline competitor, by 1\%. The average DSC metric is especially important because it summarizes segmentation quality across multiple anatomical regions, offering a comprehensive indicator of overall model accuracy and robustness.

\begin{table}[!htb]
\caption{Performance comparison of our model and baselines on ACDC using DSC as evaluation metric for the Right Ventricle (RV), Myocardium (Myo), and Left Ventricle (LV).}
\smallskip
\setlength{\tabcolsep}{10pt}
\centering
\small
\begin{tabular}{@{}lcccc@{}}
\toprule
& \multicolumn{3}{c}{ACDC} &       \\ \cmidrule(lr){2-4}
Methods          & RV     & Myo    & LV     & Avg (\%)  \\
\midrule
TransUNet \cite{chen2024transunet} & 88.86  & 84.53  & 95.73 & 89.71 \\
Swin-Unet \cite{cao2022swin}  & 88.55  & 85.62  & 95.83 & 90.00 \\
CycleMix \cite{zhang2022cyclemix}          & 88.20  & 85.80  & 91.90  & 88.63 \\
UNETR \cite{hatamizadeh2022unetr}  & 85.29  & 86.52  & 94.02  & 86.61 \\
Rolling-UNet \cite{liu2024rolling}  & 88.00 & 89.00  & 93.36  & 90.12 \\
TABNet \cite{zhang2025tabnet}  & 89.20  & \textbf{90.40}  & 93.70  & 91.10 \\
nnFormer \cite{zhou2023nnformer}  & 90.94  & 89.58  & 95.65  & 92.06 \\
AttTransCFusion \cite{zhou2025attention}  & \underline{91.30}  & 89.70  & 95.80  & \underline{92.30} \\
ACM-UNet \cite{huang2025acm}  & 90.61  & \underline{89.94}  & \underline{96.31}  & 92.29 \\
\midrule
\textbf{KAAN} & \textbf{93.55}  & 89.52  & \textbf{96.83}  & \textbf{93.30} \\
\bottomrule
\label{Table:ACDC}
\end{tabular}
\end{table}

\smallskip\noindent Table~\ref{Table:Synapse} presents a quantitative comparison on the Synapse multi-organ segmentation benchmark, where KAAN achieves the highest average DSC  and the lowest HD95, outperforming all competing methods. In terms of segmentation accuracy, KAAN yields a relative performance improvement of 0.69\% over the strongest CCVim baseline, indicating a consistent gain in overall segmentation quality. Although this improvement appears modest in absolute terms, it is notable given the challenging nature of the Synapse benchmark and the small variance typically observed in DSC scores. More importantly, KAAN demonstrates substantial gains in boundary accuracy when compared to I2U-Net-Large, which achieves the lowest HD95, corresponding to a relative error reduction of 48.69\%. This significant reduction highlights the ability of KAAN to produce anatomically consistent boundaries across diverse organ structures. Furthermore, the simultaneous improvement in both overlap-based (DSC) and boundary-based (HD95) metrics demonstrates the effectiveness of the proposed global-local attention and DualKAN modules in capturing fine-grained structural details while maintaining global contextual coherence.

\begin{table}[!htb]
	\setlength{\tabcolsep}{22pt}
	\centering
	\caption{Performance comparison of our model and baselines on the Synapse dataset using DSC and HD95 as evaluation metrics averaged across all the eight organs (classes).}
	\label{tab:synapse}
\small
	\begin{tabular}{@{}lcc@{}}
		\toprule
		Method & Avg DSC $\uparrow$ & Avg HD95 $\downarrow$ \\
		\midrule
		TransUNet~\cite{chen2024transunet} &  77.49 & 31.69 \\
		Swin-UNet~\cite{cao2022swin} &  79.13 & 21.55 \\
		UNETR~\cite{hatamizadeh2022unetr} & 78.35 & 18.59 \\
		MT-Unet~\cite{wang2022mixed} &  79.38 & 26.59 \\
		I2U-Net-Large~\cite{dai2024i2u} &  78.13 & \underline{14.83} \\
		MISSFormer~\cite{huang2022missformer} & 81.96 & 15.40 \\
		VM-UNet~\cite{ruan2024vm} &  80.43 & 19.21 \\
		CoTransUNet~\cite{gao2025collaborative} &  82.39 & 17.51 \\
		CCVim~\cite{zhu2025merging} &  \underline{82.65} & 17.83 \\
		\midrule
		\textbf{KAAN} & \textbf{83.22} & \textbf{7.61} \\
		\bottomrule
		\label{Table:Synapse}
	\end{tabular}
\end{table}

\begin{figure*}[!htb]
\begin{center}
\includegraphics[width=.98\linewidth]{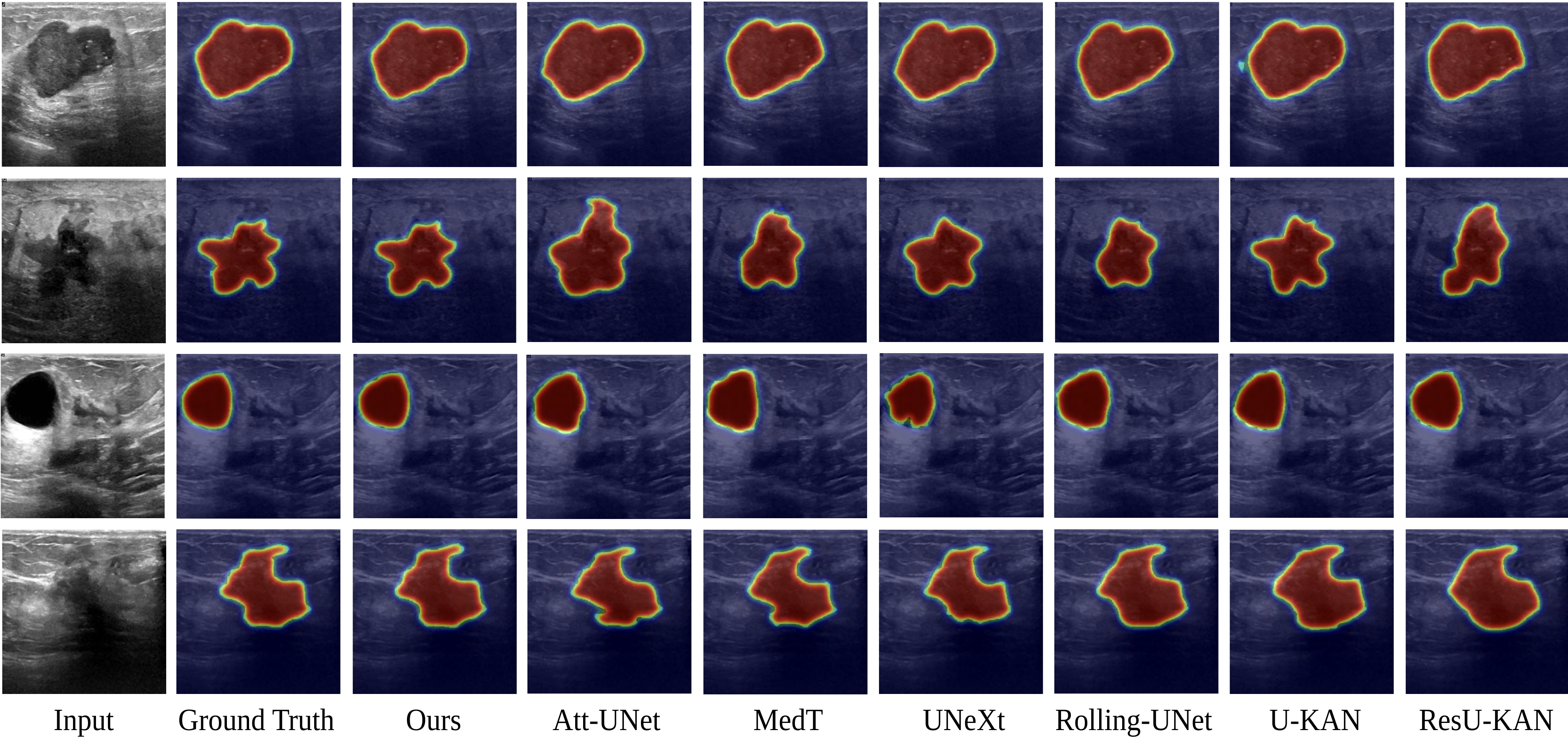}
\end{center}
\caption{\textbf{Qualitative comparison of segmentation results on the BUSI dataset.} Heatmap visualizations illustrate the predicted masks from KAAN and competing baselines against ground-truth annotations. KAAN consistently produces more accurate and anatomically aligned boundaries, particularly for irregular and complex tumor morphologies.}
\label{Fig:BUSI}
\end{figure*}

\paragraph{Qualitative Results} Figure~\ref{Fig:BUSI} presents a qualitative comparison of segmentation outputs generated by KAAN and several state-of-the-art baselines on the BUSI dataset. The predicted masks are visualized as heatmaps and compared against ground-truth annotations derived from the original input images. In the first row, all models achieve reasonable segmentation performance; however, KAAN delivers the most precise boundary reconstruction, producing contours that are cleaner and more anatomically aligned than those of ResU-KAN and other baselines. The second row illustrates a highly irregular, star-shaped lesion where most competing methods fail to capture protrusions and concave regions accurately. In contrast, KAAN closely adheres to the true lesion outline, demonstrating superior fidelity in modeling complex geometries. The third row depicts a relatively regular lesion, where both KAAN and ResU-KAN perform comparably well, while other models exhibit noticeable segmentation errors, underscoring their weaker boundary adherence even in less challenging cases. Finally, the fourth row highlights KAAN's robustness in handling uneven shapes, preserving fine structural details that competing methods consistently miss.

\begin{figure*}[!htb]
\begin{center}
\includegraphics[width=.98\linewidth]{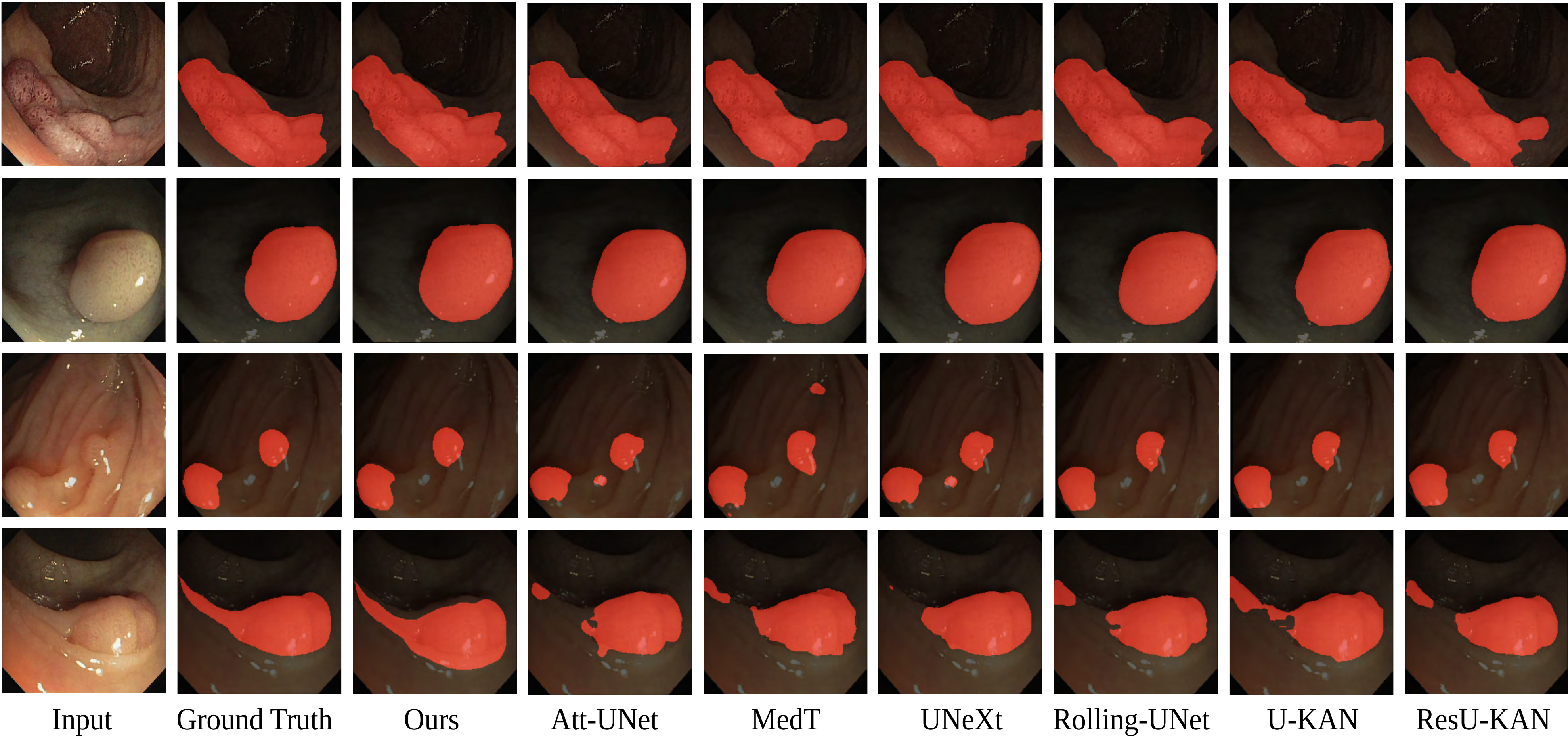}
\end{center}
\caption{\textbf{Qualitative comparison of segmentation results on the CVC-ClinicDB dataset.} Predicted masks (red overlays) from KAAN and competing baselines are shown alongside ground-truth annotations. KAAN demonstrates superior boundary adherence, particularly for irregular polyp shapes.}
\label{Fig:CVC}
\end{figure*}

\begin{figure*}[!htb]
\begin{center}
\includegraphics[width=.98\linewidth]{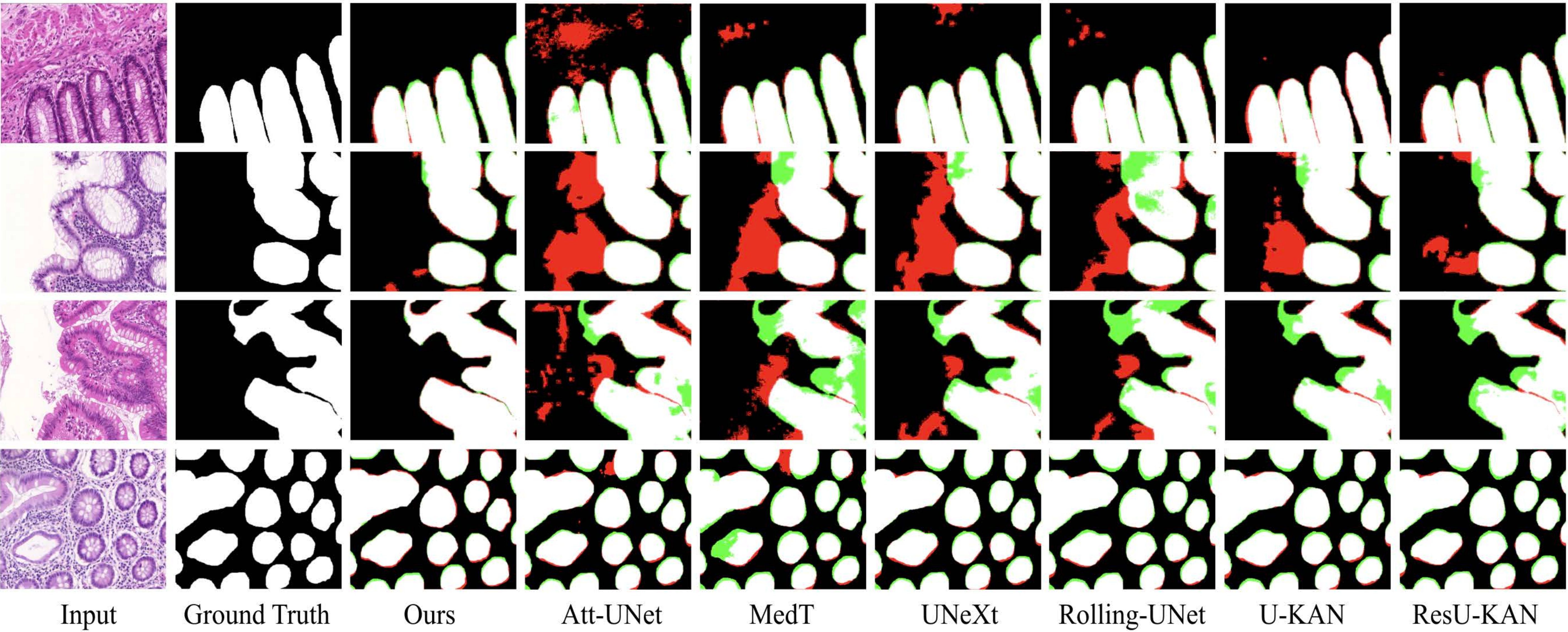}
\end{center}
\caption{\textbf{Qualitative comparison of segmentation results on the GlaS dataset.} Over-segmentation is highlighted in red and under-segmentation in green relative to ground-truth masks. KAAN consistently achieves tighter boundary adherence and reduced segmentation errors compared to competing baselines, particularly in regions with overlapping tissues and complex glandular structures.}
\label{Fig:GLAS}
\end{figure*}

\begin{figure*}[!htb]
\begin{center}
\includegraphics[width=.98\linewidth]{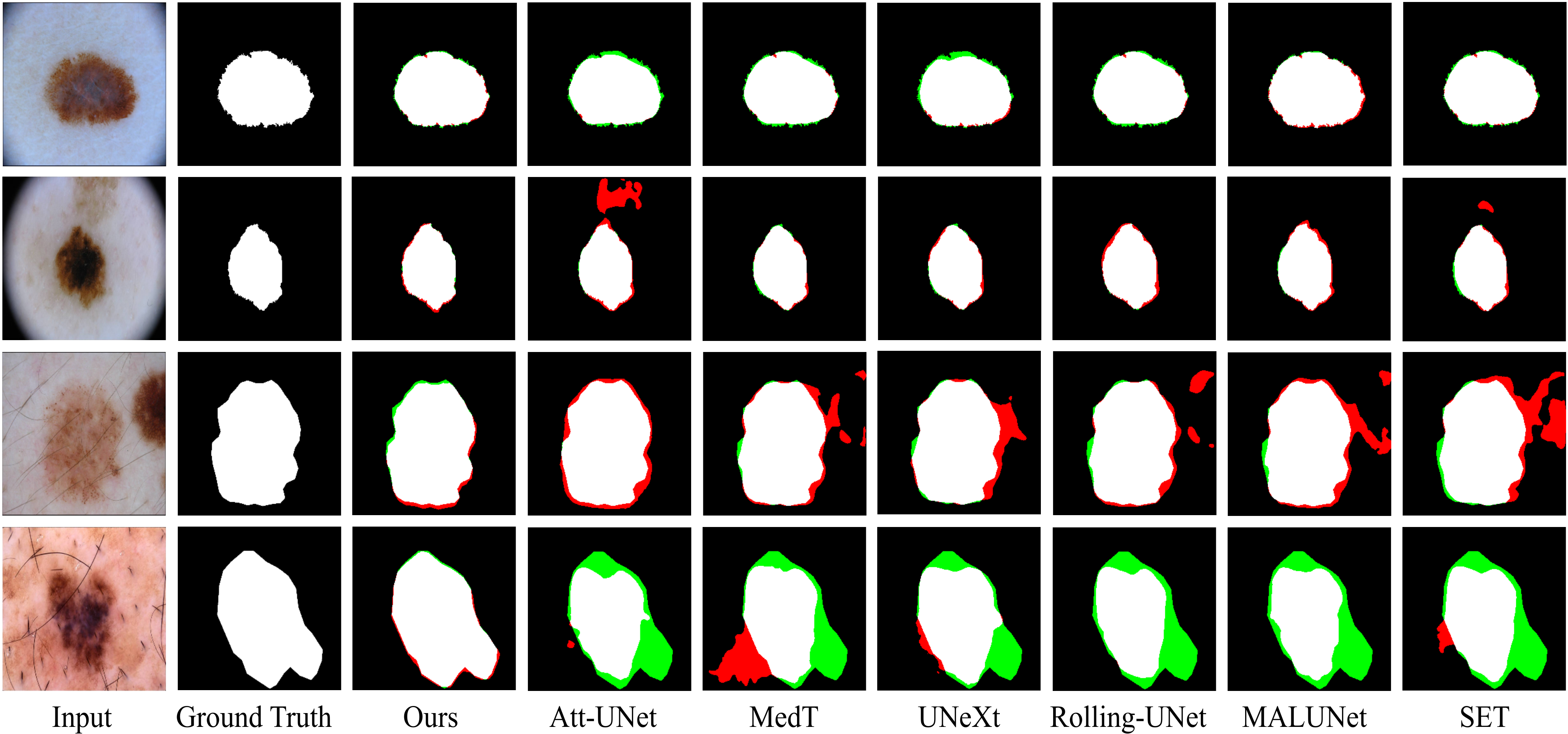}
\end{center}
\caption{\textbf{Qualitative comparison of segmentation results on the ISIC dataset.} Predicted masks from KAAN and competing baselines are shown alongside ground-truth annotations. KAAN consistently achieves superior boundary precision and structural fidelity, particularly for irregular lesion shapes.}
\label{Fig:ISIC}
\end{figure*}

\begin{figure*}[!htb]
\begin{center}
\includegraphics[width=.98\linewidth]{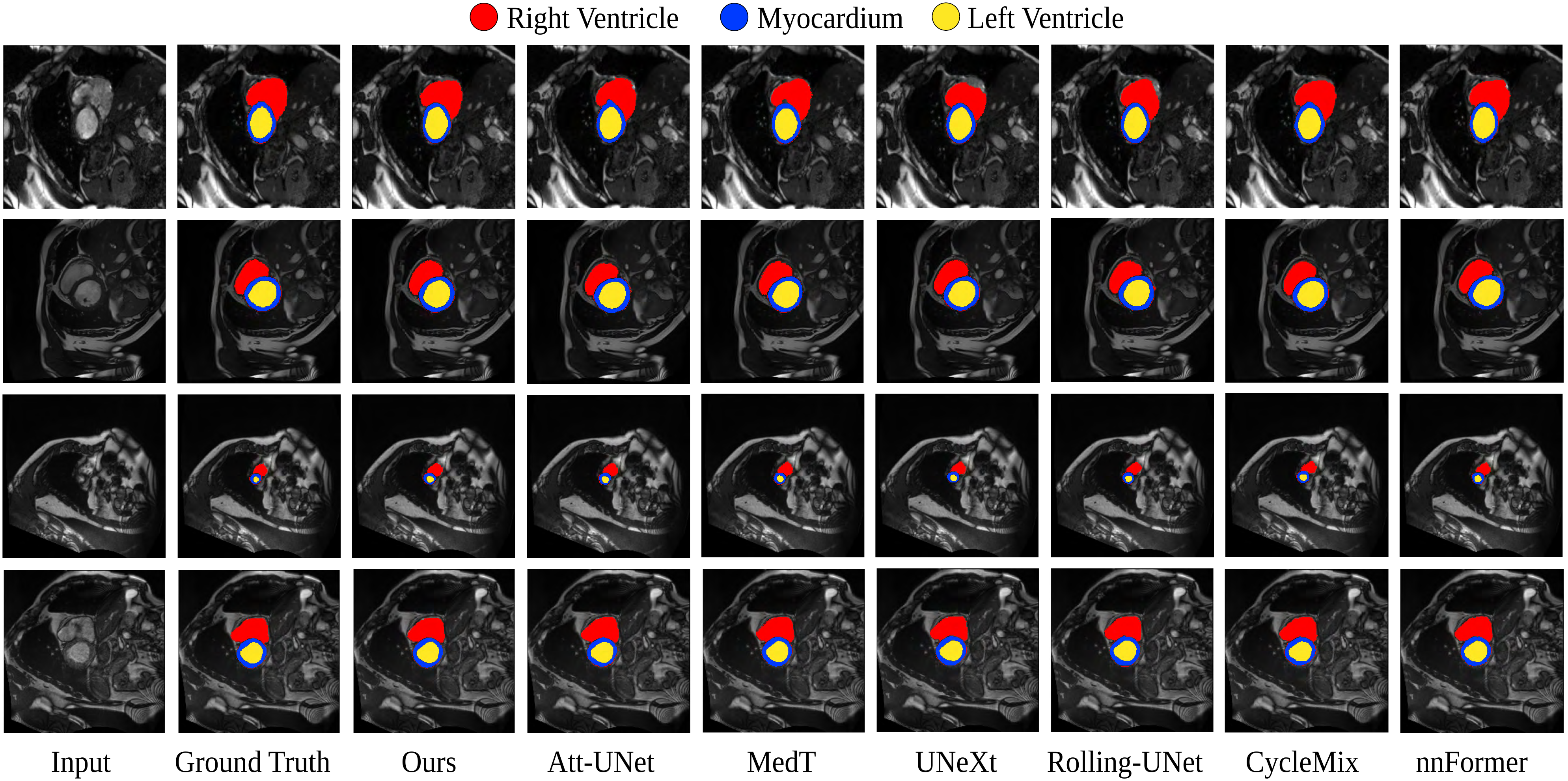}
\end{center}
\caption{\textbf{Qualitative comparison of segmentation results on the ACDC dataset.} Predictions for Right Ventricle (RV), Myocardium (Myo), and Left Ventricle (LV) are shown alongside ground-truth annotations. KAAN consistently achieves superior boundary accuracy and structural fidelity compared to competing baselines, particularly in anatomically challenging regions.}
\label{Fig:ACDC}
\end{figure*}

\smallskip\noindent Figure~\ref{Fig:CVC} provides a qualitative comparison of segmentation outputs on the CVC-ClinicDB dataset, contrasting KAAN with several strong baselines. Predicted segmentation masks are visualized as red overlays and compared against ground-truth annotations derived from the original input images. In the first two rows, most baseline models exhibit noticeable boundary inaccuracies, failing to capture the true polyp contours with sufficient precision. While ResU-KAN performs reasonably well in the first image and slightly better in the second, likely due to the more regular, oval-shaped structure, its predictions still lack the fine boundary adherence achieved by KAAN. The third row highlights a challenging case where Att-UNet, MedT, and UNeXt introduce false positive regions, an error avoided by KAN-based models. Among these, KAAN demonstrates superior accuracy in delineating the left-bottom corner region, outperforming both U-KAN and ResU-KAN in terms of structural fidelity. The fourth row presents an irregular polyp with complex connectivity requirements; here, KAAN efficiently reconstructs the entire region of interest, preserving continuity and minimizing fragmentation, whereas competing methods fail to achieve complete coverage.

\smallskip\noindent Figure~\ref{Fig:GLAS} presents a qualitative comparison of segmentation performance on the GlaS dataset, highlighting KAAN's effectiveness relative to competing baselines. Over-segmentation errors are marked in red and under-segmentation in green, providing a clear visual assessment against ground-truth annotations. In the first row, most models perform comparably, with all baselines avoiding background over-segmentation; however, KAAN maintains precise boundary alignment without introducing extraneous regions. The second row demonstrates a more challenging case, where KAAN achieves the lowest segmentation error and remains closest to the ground truth, while ResU-KAN and KAN exhibit noticeable over-segmentation artifacts. The third and fourth rows follow a similar trend: KAAN consistently minimizes erroneous regions and preserves glandular structure integrity, whereas ResU-KAN performs reasonably well only in the fourth row but still falls short upon closer inspection.

\smallskip\noindent Figure~\ref{Fig:ISIC} shows a qualitative comparison of segmentation outputs on the ISIC dataset, showcasing predictions from KAAN alongside several strong baselines. Over-segmentation and under-segmentation regions are highlighted relative to ground-truth masks, providing a clear visual assessment of boundary adherence. In the first row, most models produce reasonably accurate segmentations; however, KAAN achieves the cleanest boundary alignment, eliminating scattered errors that remain visible in competing methods. The second row introduces a more irregular lesion shape, where KAAN maintains a close fit to the true contour, while models such as SET and Rolling-UNet exhibit noticeable deviations along the lesion border. A similar trend is observed in the third and fourth rows: KAAN consistently preserves the essential lesion structure with minimal erroneous regions, whereas competing baselines introduce either excessive smoothing or boundary leaks, compromising segmentation fidelity.

\smallskip\noindent Figure~\ref{Fig:ACDC} illustrates a qualitative comparison of segmentation performance on the ACDC dataset across three critical cardiac structures: Right Ventricle (RV), Myocardium (Myo), and Left Ventricle (LV). For RV segmentation, most baselines capture the general shape but exhibit noticeable deviations along the outer curvature, resulting in irregular boundaries. In contrast, KAAN aligns more faithfully with the ground truth, producing smoother and anatomically consistent contours. The Myocardium presents a greater challenge due to its thin, ring-like structure and ambiguous boundaries; here, KAAN demonstrates superior precision by preserving structural continuity and minimizing segmentation gaps, whereas several baselines, including Rolling-UNet and CycleMix, introduce discontinuities or excessive thickness that compromise anatomical accuracy. The advantage of KAAN becomes even more pronounced in LV segmentation, where competing models frequently suffer from inward collapses or outward spillover, distorting the geometry. KAAN, however, reconstructs the LV boundary with high fidelity, maintaining both shape integrity and spatial localization.

\paragraph{Inference Performance Analysis} Table~\ref{tab:latency} reports the inference performance of KAAN compared to several state-of-the-art segmentation models on the BUSI dataset in terms of latency per image and frames per second (FPS). KAAN demonstrates a favorable balance between computational efficiency and inference speed. While lightweight models such as UNeXt achieve the highest throughput due to their simplified MLP design, they typically sacrifice representational capacity and segmentation accuracy. In contrast, Transformer-based models such as MedT exhibit significantly higher latency and lower throughput, limiting their suitability for real-time deployment. Compared to recent KAN-based and hybrid architectures, KAAN maintains competitive efficiency, outperforming U-KAN in both latency and FPS. While methods such as ResU-KAN achieve slightly lower latency, KAAN offers a more balanced trade-off between speed and performance. These results demonstrate that our model achieves efficient inference without compromising segmentation quality, making it well-suited for deployment in resource-constrained computational environments.
\begin{table}[!htb]
	\setlength{\tabcolsep}{17pt}
	\caption{Latency per image (ms) and frames per second (FPS) comparison of our model and strong baselines on BUSI.}
	\centering
	\begin{tabular}{@{}lrr@{}}
		\toprule
		Method & Latency per image$\downarrow$ & FPS$\uparrow$ \\
		\midrule
		MedT~\cite{Val2021medical} & 285.71 & 5.43 \\
		Rolling-Unet~\cite{liu2024rolling} & 32.19 & 16.04 \\
		UNeXt~\cite{valanarasu2022unext} & 3.06 & 326.79 \\
		U-KAN~\cite{li2025u} & 9.66 & 103.54 \\
		ResUKAN~\cite{wang2025resu} & 5.57 & 181.23 \\
		UWT-Net~\cite{zhang2025uwt}& 7.71 & 129.77\\
		SET~\cite{wang2025set}& 20.72 & 48.93 \\
		\midrule
		\textbf{KAAN} & 6.91 & 153.76 \\
		\bottomrule
	\end{tabular}
	\label{tab:latency}
\end{table}

\subsection{Ablation Studies}
To assess the contribution of individual components within the AttenKAN block, we conducted ablation experiments on the BUSI dataset, focusing on their impact on segmentation performance measured by IoU and DSC. Table~\ref{Tab:abs1} summarizes the results of these experiments. When the global-local attention mechanism is removed, the IoU decreases by 2.82\% and the DSC by 1.40\%, indicating its key role in capturing both fine-grained local details and broader contextual information. The effect of omitting the DualKAN module is even more pronounced, with IoU and DSC dropping by 4.86\% and 2.85\%, respectively. This substantial decline highlights the importance of incorporating KAN layers within dual branches, which leverage multi-head self-attention along height and width dimensions to model anisotropic spatial dependencies effectively. The combined presence of both components confirms that the synergy between global-local attention and DualKAN is essential for achieving robust and accurate segmentation.

\begin{table}[!htb]
\caption{Effect of the core components of the AttenKAN block.}
\setlength{\tabcolsep}{14pt}
\medskip
\centering
\begin{tabular}{cccc}
\toprule
\multicolumn{2}{c}{Component} & \multicolumn{2}{c}{Metric (\%)} \\
\cmidrule(lr){1-2} \cmidrule(lr){3-4}
Global-Local & DualKAN & IoU & DSC \\
\midrule
\xmark  & \cmark & 65.83 & 78.85 \\
\cmark & \xmark & 63.79 & 77.40 \\
\cmark & \cmark & \textbf{68.65} & \textbf{80.25}\\
\bottomrule
\end{tabular}
\label{Tab:abs1}
\end{table}

\medskip\noindent Table~\ref{Tab:abs2} reports the impact of employing KAN layers within the DualKAN module compared to conventional MLP layers. The results show that integrating KANs with multi-head self-attention substantially improves the modeling of complex nonlinear relationships and long-range spatial dependencies, thereby contributing to superior feature representation and enhanced segmentation performance.

\begin{table}[!htb]
\caption{Effect of using MLP vs. KAN in the DualKAN module.}
\smallskip
\setlength{\tabcolsep}{42pt}
\centering
\begin{tabular}{@{}lcc@{}c}
\toprule
Method & IoU & DSC \\
\midrule
MLP   & 66.90 & 79.56 \\
KAN  & \textbf{68.65} & \textbf{80.25}\\
\bottomrule
\end{tabular}
\label{Tab:abs2}
\end{table}

\medskip\noindent Table~\ref{Tab:abs3} compares the performance of single-branch and dual-branch configurations within the DualKAN module. Employing a single branch leads to a decrease of 1.87\% in IoU and 0.87\% in DSC, indicating a clear performance degradation. These results emphasize that the dual-branch design, which integrates multi-head self-attention with KAN layers, provides a more effective mechanism for capturing anisotropic spatial dependencies and complex nonlinear interactions, thereby yielding superior segmentation accuracy compared to the single-branch alternative.

\begin{table}[!htb]
\caption{Effect of single- and dual-branch configurations in the DualKAN module.}
\smallskip
\setlength{\tabcolsep}{27pt}
\centering
\begin{tabular}{@{}lcc@{}c}
\toprule
DualKAN Configuration & IoU & DSC \\
\midrule
Single    & 66.78 & 79.38 \\
Dual  & \textbf{68.65} & \textbf{80.25}\\
\bottomrule
\end{tabular}
\label{Tab:abs3}
\end{table}

\section{Conclusion}
In this paper, we introduced KAAN, an attention-driven KAN architecture for medical image segmentation, designed to bridge the gap between expressive nonlinear modeling and multi-scale feature fusion. By integrating convolutional feature extraction with AttenKAN modules, which combine global-local attention and the novel DualKAN design, KAAN effectively captures both fine-grained local details and long-range contextual dependencies. The use of KAN layers parameterized with Bernstein polynomial basis functions introduces a powerful functional approximation capability, which enables the network to model complex anatomical structures. Coupled with a U-shaped encoder-decoder design, KAAN achieves robust multi-scale feature integration while maintaining computational efficiency. Extensive quantitative evaluations across five benchmark datasets demonstrate that KAAN consistently outperforms state-of-the-art methods, while qualitative results confirm its ability to accurately delineate boundaries and reduce segmentation artifacts. Importantly, KAAN delivers this superior accuracy with significantly lower FLOPs and parameter counts compared to competing architectures. For future work, we plan to extend KAAN to 3D volumetric segmentation, and investigate its integration into multi-modal imaging pipelines to further enhance generalization and scalability.

\subsection*{Statements and Declarations}
\noindent{\textbf{Ethical Approval}}\quad This article does not contain any studies with human participants performed by any of the authors.

\smallskip\noindent{\textbf{Author Contribution Declaration}}\quad D.A. conceptualized the framework and conducted the comprehensive experiments, including model training and evaluation on benchmark datasets with ablation studies, and wrote the initial draft focusing on methodology and results. A.B.H. provided overall supervision and critical revisions to the final draft for clarity, novelty, and technical rigor. Both authors contributed to the analysis of results, reviewed the manuscript and approved the final version.

\smallskip\noindent{\textbf{Conflict of Interest}}\quad The authors declare that they have no financial or personal interests to disclose.

\smallskip\noindent{\textbf{Funding}}\quad This work was supported in part by Natural Sciences and Engineering Research Council of Canada.

\smallskip\noindent{\textbf{Data Availability}}\quad The datasets used in the experiments are publicly available.

\bibliographystyle{ieeetr}
\bibliography{references} 

\end{document}